\documentclass[conference,a4paper]{IEEEtran}
\usepackage[T1]{fontenc}
\usepackage[utf8]{inputenc}
\usepackage{graphicx}
\usepackage{amsmath,amssymb,amsfonts}
\usepackage{booktabs}
\usepackage{array}
\usepackage{balance}
\usepackage{cite}
\usepackage{url}
\usepackage{microtype}
\usepackage{xcolor}
\graphicspath{{./}}
\begin{document}
\title{VarLagNet: Variable-Specific Lag Routing for Multivariate Time Series Forecasting}
\author{
\IEEEauthorblockN{Zihao Lv}
\IEEEauthorblockA{College of Computer and Information Science\\Southwest University\\Chongqing, China\\xndx463@email.swu.edu.cn}
}
\maketitle

\begin{abstract}
Multivariate time series contain variables with different temporal response scales. A fixed temporal filter can underrepresent this variation. A large cross-variable model can also add cost without improving every channel. This paper proposes VarLagNet, a compact forecasting architecture that adapts temporal filtering at the variable level. A bank of depthwise filters samples several fixed dilation scales. A small gate uses the observed input window to assign a separate mixture to each variable. A static low-rank map then shares information across variables. A shared linear head predicts the full future horizon in one pass. Experiments on seven real-world benchmarks show that VarLagNet achieves competitive forecasting accuracy with low computational overhead.
\end{abstract}

\section{Introduction}

Multivariate forecasting supports electricity planning, traffic monitoring, and equipment operation \cite{ref1,ref2,ref3,11684859,11192780,chen2025battery,lin2025traffic,yang2025traffic,xu2023traffic}. Its variables can respond over different time scales. One may change within a few observations, while another depends on a broader interval. Useful scales can also change between input windows \cite{yuan2026ekf,yuan2023kalman,yuan2020temporal}. A forecasting model should represent this variation at a controlled computational cost \cite{mei2024dual,mo2024semi,ref6,11180920,wang2025biased,chen2025adaptive,wu2024regularization,chen2024dynamicqos,luo2021depth}.

Recent work offers several approaches. Simple linear models remain strong forecasting baselines \cite{ref7}. PatchTST represents temporal patches and shares a model across channels \cite{ref8}. iTransformer treats variables as tokens \cite{ref9}. TimeMixer and TSMixer use structured mixing operations \cite{ref10}, \cite{ref11}. ModernTCN revisits convolutional design for general time series analysis \cite{ref12}. These studies motivate a practical question: can a small model benefit from selecting temporal filter scales separately for each variable and each observed window?

To address these issues, we propose VarLagNet, a compact forecasting model that performs variable-specific temporal routing and efficient cross-variable interaction. VarLagNet first applies a bank of depthwise temporal filters with different dilation rates to capture information from multiple lag scales. A lightweight router then assigns an input-dependent mixture of these filters to each variable, allowing the temporal representation to adapt to both the observed window and the variable being modeled. To further capture dependencies among variables \cite{chen2025khop,yuan2025nodecollaboration,chen2024sdgnn,wu2023graph}, we introduce a static low-rank mapping \cite{yuan2024industrial,yuan2023divergence,yuan2020fast,li2025semi} that enables cross-variable information exchange with limited additional cost. Finally, a shared linear projection maps the learned representations directly to the full forecasting horizon. Through this design, VarLagNet combines adaptive variable-specific temporal modeling with lightweight cross-variable interaction. Our main contributions are summarized as follows:

\begin{itemize}
\item
  We propose VarLagNet, a compact multivariate time series forecasting model that combines variable-specific temporal modeling with efficient cross-variable interaction.
\item
  We introduce a variable-specific lag routing mechanism built upon multi-scale depthwise temporal filters. An input-dependent router adaptively assigns different mixtures of temporal filters to individual variables, allowing the model to capture heterogeneous lag patterns across variables.
\item
  We design a low-rank cross-variable interaction module that enables information exchange across variables with limited computational overhead. Extensive experiments on seven real-world benchmarks demonstrate that VarLagNet achieves competitive forecasting performance while maintaining high computational efficiency.
\end{itemize}

\section{Related Work}

\subsection{Linear and Mixing-Based Models}

Recent studies have shown that simple linear and mixing-based architectures can achieve strong performance in multivariate time series forecasting. DLinear decomposes the input sequence and applies linear projections for forecasting \cite{ref7}. TSMixer alternates temporal and feature mixing to capture dependencies along different dimensions \cite{ref11}. TimeMixer further models temporal patterns across multiple scales through structured multiscale mixing \cite{ref10}. These methods demonstrate that effective forecasting does not necessarily require highly complex architectures. However, effectively capturing diverse temporal patterns while preserving the efficiency of lightweight architectures remains challenging \cite{wu2024recovery,wu2023doublenorm}.

\subsection{Transformers and Convolutional Forecasting}

Transformer-based models have been widely explored for multivariate time series forecasting. PatchTST represents temporal sequences as patches and adopts channel-independent modeling \cite{ref8}. iTransformer treats individual variables as tokens to capture cross-variable dependencies \cite{ref9}. Convolutional architectures provide another effective approach to temporal modeling \cite{wang2026highorder,wang2026gtcn}. ModernTCN systematically adapts convolutional designs to time series analysis \cite{ref12}, and dilated temporal convolutions have long been used to capture dependencies over different temporal ranges \cite{ref13}. More recently, ACNet combines multi-resolution and deformable convolutions to adapt temporal feature extraction \cite{ref14}. Despite these advances, efficiently capturing temporal dependencies across different scales remains an important consideration in forecasting model design \cite{han2025sgddyg,wang2025gta2t,wu2024sampling,luo2023neulft}.

\subsection{Neural, Visibility-Graph, and Trajectory Forecasting}

Neural forecasting has developed recurrent, convolutional, attention-based, and hierarchical architectures, as reviewed by Benidis et al. \cite{benidis2022survey}. LSTNet represents long- and short-term temporal patterns \cite{lai2018lstnet}, while DeepAR learns probabilistic autoregressive forecasts across related series \cite{salinas2020deepar}. Informer addresses efficient long-sequence forecasting \cite{zhou2021informer}, Temporal Fusion Transformers target interpretable multi-horizon prediction \cite{lim2021tft}, and NHITS uses neural hierarchical interpolation \cite{challu2023nhits}.

A complementary line encodes time series as complex or visibility graphs. Complex-network forecasting and construction-cost-index prediction demonstrate this perspective \cite{mao2019timeseries,mao2019construction,mao2021construction}. Visibility-attention graph representations and similarity-based visibility graph networks extend this direction to general forecasting and carbon-price prediction \cite{mao2023visibility,mao2023simvgnets}. Related mobility applications include personal-location prediction using individual and group trajectories, and prediction from sparse trajectories \cite{huang2019personal,huang2019sparse}. Behavior-aware representations and decoupled spatiotemporal motion trends have been studied for human-motion prediction \cite{huang2025behavior,huang2025motion}; VKTNet studies pedestrian intention and trajectory prediction with a visual Kolmogorov-Arnold Transformer \cite{huang2026vktnet}.

\subsection{Tensor, Graph, and Sparse-Data Representations}

Tensor models provide structured representations for interactions across multiple data dimensions. Neural Tucker factorization, auto-encoding Tucker factorization, and low-rank orthogonal tensor compression explore neural representation and model compression \cite{list22,list26,list53}. Attention-based neural tensor factorization, multi-aspect self-attending Tucker factorization, and accelerated neural non-negative tensor factorization further study representation flexibility \cite{list35,list41,list42}. Dynamic graph mixing, tensor causal convolution, and spatiotemporal graph-neural tensor factorization address coupled spatiotemporal structure \cite{list23,list24,list33}. Sampling-neighborhood regularization and adaptive bias extension have been developed for dynamic QoS estimation, while proximal-ADMM tensor factorization represents dynamic cryptocurrency transaction networks \cite{list30,list32,list39}.

Graph-specific representation designs include modularized graph convolution and graph linear convolution pooling \cite{list25,list48}. Attribute-augmented community search, attributed graph clustering, and symmetry- and graph-regularized matrix factorization study graph structure at different levels \cite{list28,list37,list65}. Multi-metric, outlier-resilient, and nonnegative autoencoder models also address high-dimensional incomplete data \cite{list29,list50,list63}. These studies provide a broader context for compact cross-variable representations and the factorized correction in VarLagNet.

\subsection{Adaptive Optimization and Efficient Factor Learning}

Learning efficiency is another central issue in latent-factor modeling. Adaptive PID, diversified PID error refinement, proportional-integral enhancement, and fuzzy PID stochastic-gradient methods incorporate feedback mechanisms into factor learning \cite{list03,list07,list09,list11}. Non-gradient hash-factor learning, stochastic-reorientation particle swarm optimization, and genetic two-step optimization investigate alternative learning strategies \cite{list18,list21,list27}. Adaptive ADMM, generalized Nesterov-accelerated second-order learning, and distributed adaptive second-order factor models further expand the optimization toolkit \cite{list57,list62,list71}. Parallel and asynchronous stochastic-gradient methods address computational scale, with a recent review organizing parallel optimization for incomplete matrix factorization \cite{list31,list61,list64,list68}. Robust coevolutionary neural optimization has also been studied for constrained nonconvex problems \cite{list69}. These papers motivate attention to the computational cost of representation learning; VarLagNet uses the jointly trained forecasting procedure specified in Section IV.

\subsection{Broader Applications of Structured Learning}

Structured tensor representations have been applied to electricity-theft detection through contrastive distillation \cite{list19}. Clinical and biological examples include patient-visit hypergraph diagnosis prediction, hierarchical-cluster-aware pathological grading, graph-based miRNA-drug association prediction, and multi-view protein-complex identification \cite{list02,list36,list38,list40}. Fuzzy mixture-of-experts aggregation with multiscale state-space features has been studied for organoid identification \cite{list43}. Structure-preserving self-attention, sequence-relative asymmetric convolution, and tensor decomposition with distillation have also been explored in image fusion, emotion analysis, and aerial-object detection \cite{list47,list49,list58}. Other applications include multiscale graph distillation for session recommendation and multichannel sentiment analysis \cite{list44,list45}, together with fuzzy-ensemble and machine-learning methods for robot calibration \cite{list46,list59}. Continuous distributed constraint optimization and iterative role negotiation provide further examples of structured optimization \cite{list55,list70}. These application papers are cited for their representation and optimization designs; the forecasting baselines and evaluation datasets used in this paper remain those specified in the experimental setup.

\section{Methodology}

\subsection{Problem Formulation and Overview}

Given a multivariate historical window $\mathbf{X}\in\mathbb{R}^{L\times C}$, where \emph{L} denotes the look-back length and \emph{C} is the number of variables, VarLagNet models temporal dependencies through variable-specific lag filtering and input-adaptive scale selection. Fig. 1 illustrates the overall architecture.

VarLagNet first normalizes each variable independently within the input window. The normalized sequence is then processed by a bank of depthwise temporal filters with different dilation rates. These branches capture temporal patterns over multiple receptive fields without mixing information across variables. A lightweight router generates variable-specific weights over the filter branches according to the current input window. The routed temporal representation is subsequently passed through a factorized cross-variable transformation to exchange information among variables. Finally, a shared linear head directly maps the historical representation to all future steps.

\begin{figure*}[!t]
\centering
\includegraphics[width=0.97\textwidth]{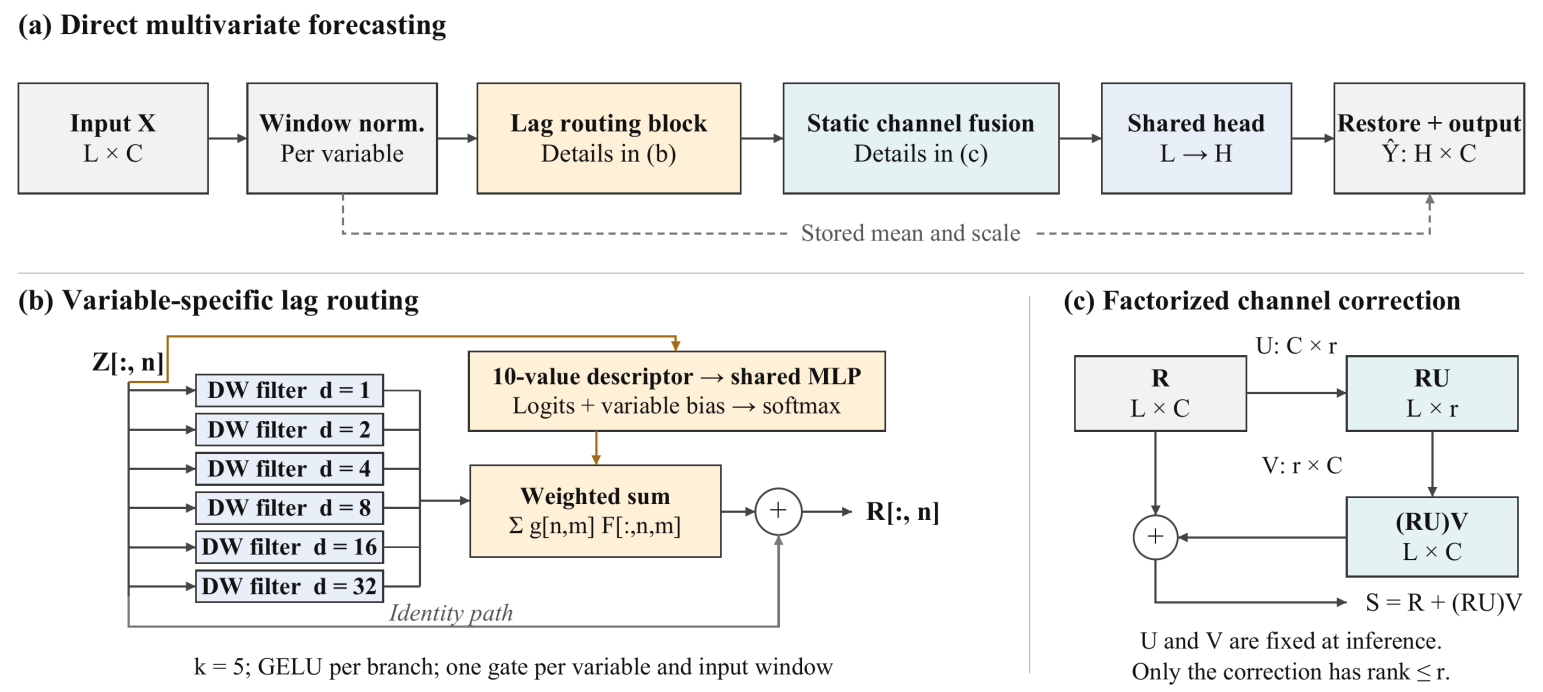}
\caption{VarLagNet architecture. (a) End-to-end forecasting. (b) Per-variable mixing of depthwise temporal branches. (c) Static factorized channel correction. Dashed arrows carry input-window statistics for output restoration. $C$ denotes the number of variables.}
\label{fig:architecture}
\end{figure*}

\subsection{Window Normalization}

Variables can differ in level and scale \cite{yuan2018preprocessing}. We normalize each observed window independently and restore its statistics at the output, following the reversible normalization principle \cite{ref15}. For variable n, we compute

\begin{equation}\label{eq:normalization}
\begin{aligned}
\mu_n&=\frac{1}{L}\sum_{t=1}^{L}X_{t,n},\\
\sigma_n&=\sqrt{\frac{1}{L}\sum_{t=1}^{L}(X_{t,n}-\mu_n)^2+\varepsilon},\\
Z_{t,n}&=\frac{X_{t,n}-\mu_n}{\sigma_n}.
\end{aligned}
\end{equation}

We set $\varepsilon=10^{-5}$ and use no learned affine transform in this step. These statistics are computed from X alone. They are distinct from the dataset scaler, which is fitted only on the training split. Window normalization makes the routing descriptor focus on relative shape rather than absolute magnitude.

\subsection{Variable-Specific Lag Routing}

The filter bank samples several temporal spans without mixing channels. Branch m uses dilation $d_m$ and kernel length k. Its output is

\begin{equation}\label{eq:depthwise}
F_{t,n,m}=\operatorname{GELU}\!\left(
\sum_{j=0}^{k-1}w_{n,m,j}
Z_{\max(1,t-jd_m),n}+c_{n,m}\right).
\end{equation}

The index $\max(1,t-jd_m)$ applies left replication at the window boundary. Each variable has its own weights w and bias c in every branch. GELU denotes the Gaussian error linear unit. We use M = 6 branches, k = 5, and dilations \{1, 2, 4, 8, 16, 32\}. Their spans are \{5, 9, 17, 33, 65, 129\} observations. These are branch spans; the prediction head can still access all L positions.

A shared router maps a short descriptor of each normalized variable to M branch weights. The descriptor preserves coarse temporal order through eight consecutive bin means. Let $a_i=\lfloor iL/8\rfloor$, with $L\geq 8$. We append the final value and the mean absolute first difference:

\begin{equation}\label{eq:descriptor}
\begin{aligned}
p_{n,i}&=\frac{\sum_{t=a_{i-1}+1}^{a_i}Z_{t,n}}{a_i-a_{i-1}},\quad i=1,\ldots,8,\\
p_{n,9}&=Z_{L,n},\\
p_{n,10}&=\frac{1}{L-1}\sum_{t=2}^{L}|Z_{t,n}-Z_{t-1,n}|.
\end{aligned}
\end{equation}

The gate is then defined as

\begin{equation}\label{eq:routing-gate}
\mathbf{g}_n=\operatorname{softmax}\!\left(
\frac{\mathbf{W}_2\operatorname{GELU}(\mathbf{W}_1\mathbf{p}_n+\mathbf{b}_1)+\mathbf{b}_2+\mathbf{e}_n}{\tau}\right).
\end{equation}

$\mathbf{W}_1$ has shape $q\times 10$ and $\mathbf{W}_2$ has shape $M\times q$. The biases $\mathbf{b}_1$ and $\mathbf{b}_2$ are shared across variables. A learned vector $\mathbf{e}_n$ supplies a variable-specific offset before softmax. We use q = 16 and temperature $\tau=1$. The same gate is applied at every position within a window, but it can change across windows and variables. The routed representation is

\begin{equation}\label{eq:routed-representation}
R_{t,n}=Z_{t,n}+\sum_{m=1}^{M}g_{n,m}F_{t,n,m}.
\end{equation}

The identity path retains the normalized observations. All branches are evaluated before mixing, so routing is a dense mixture rather than conditional branch skipping. The term ``lag routing'' refers to selecting filter spans on fixed lag grids. It does not mean learning an individual lag index or a causal dependency.

\subsection{Factorized Fusion and Prediction}

After temporal routing, a static factorized map exchanges information among variables \cite{yuan2022multilayer,wu2024mmlf}:

\begin{equation}\label{eq:factorized-fusion}
\mathbf{S}=\mathbf{R}+(\mathbf{R}\mathbf{U})\mathbf{V},\quad
\operatorname{rank}(\mathbf{U}\mathbf{V})\leq r.
\end{equation}

U has shape $C\times r$ and V has shape $r\times C$. They are trained jointly with the other parameters and remain fixed at inference. Only the correction UV is rank-constrained; the full residual map $\mathbf{I}+\mathbf{U}\mathbf{V}$ need not be low rank. This distinction preserves a direct channel-specific path. We set r = min(16, C).

A shared temporal matrix A of shape $H\times L$ projects every channel to the future horizon. With a shared bias b of length H, prediction and restoration are

\begin{equation}\label{eq:forecast-head}
\widehat{\mathbf{Y}}^{\mathrm{norm}}=\mathbf{A}\mathbf{S}+\mathbf{b}\mathbf{1}_C^{\mathsf T}.
\end{equation}

\begin{equation}\label{eq:restoration}
\widehat{Y}_{h,n}=\sigma_n\widehat{Y}_{h,n}^{\mathrm{norm}}+\mu_n.
\end{equation}

Training minimizes the mean squared error between these predictions and the future targets in dataset-standardized units. All modules are optimized jointly. No spectral transform, explicit periodic background, relation evolution module, or auxiliary prediction loss is required.

\section{Experiments}

\subsection{Experimental Setup}

All experiments are implemented in PyTorch. The proposed model and all baseline methods are optimized using the L2 loss function. Following common practices in time-series forecasting, Mean Squared Error (MSE) and Mean Absolute Error (MAE) are adopted as the primary evaluation metrics. Lower values of MSE and MAE indicate better forecasting performance. The benchmark datasets and representative baseline models used for comparison are introduced in the following subsections.

\textbf{Datasets}. We conduct extensive experiments on 7 widely used real-world time-series forecasting benchmarks, including the ETT datasets (ETTh1, ETTh2, ETTm1, and ETTm2), as well as Electricity, Traffic, and Weather. These datasets cover diverse application scenarios and exhibit considerable variations in data scale, sampling frequency, sequence length, and the number of variables, providing a comprehensive benchmark for evaluating the forecasting capability of different methods. Following the standard experimental protocol, the prediction horizons \emph{H} are set to \{96,192,336,720\} for all seven datasets. Detailed statistics and configurations of these datasets are summarized in Table I.

\begin{table}[!t]
\centering
\caption{Detailed Information About the Datasets}
\label{tab:datasets}
\footnotesize
\setlength{\tabcolsep}{3.4pt}
\begin{tabular}{lccc}
\toprule
Dataset & Variates & Granularity & Timesteps \\
\midrule
ETTh1 & 7 & 1 h & 14,400 \\
ETTh2 & 7 & 1 h & 14,400 \\
ETTm1 & 7 & 15 min & 57,600 \\
ETTm2 & 7 & 15 min & 57,600 \\
Electricity & 321 & 1 h & 26,304 \\
Traffic & 862 & 1 h & 17,544 \\
Weather & 21 & 10 min & 52,696 \\
\bottomrule
\end{tabular}
\end{table}

\begin{table*}[!t]
\centering
\caption{Comparison of Multivariate Time-Series Forecasting Results Across Seven Real-World Benchmarks (MSE/MAE). Results Are Averaged Over Four Prediction Horizons with $L=96$. Lower Is Better; Best Values Are Bold, Second-Best Underlined. Count Reports the Number of Top-1 Results.}
\label{tab:main-results}
\setlength{\tabcolsep}{3pt}
\resizebox{\textwidth}{!}{%
\begin{tabular}{lcccccccc}
\toprule
Dataset & DLinear & PatchTST & TimesNet & MSGNet & iTransformer & CycleNet & TimeXer & VarLagNet \\ \midrule
Metric & MSE/MAE & MSE/MAE & MSE/MAE & MSE/MAE & MSE/MAE & MSE/MAE & MSE/MAE & MSE/MAE \\
\midrule
ETTh1 & 0.456 / 0.452 & 0.469 / 0.455 & 0.458 / 0.450 & 0.453 / 0.453 & 0.454 / 0.448 & 0.457 / 0.441 & \underline{0.437} / \underline{0.437} & \textbf{0.435} / \textbf{0.434} \\
ETTh2 & 0.559 / 0.515 & 0.387 / 0.407 & 0.414 / 0.427 & 0.413 / 0.427 & 0.383 / 0.407 & 0.388 / 0.409 & \underline{0.368} / \underline{0.396} & \textbf{0.361} / \textbf{0.389} \\
ETTm1 & 0.403 / 0.407 & 0.387 / 0.400 & 0.400 / 0.406 & 0.400 / 0.412 & 0.407 / 0.410 & \underline{0.379} / \underline{0.396} & 0.382 / 0.397 & \textbf{0.378} / \textbf{0.393} \\
ETTm2 & 0.350 / 0.401 & 0.281 / 0.326 & 0.291 / 0.333 & 0.289 / 0.330 & 0.288 / 0.332 & \textbf{0.266} / \underline{0.314} & 0.274 / 0.322 & \underline{0.268} / \textbf{0.313} \\
Electricity & 0.212 / 0.300 & 0.205 / 0.290 & 0.193 / 0.295 & 0.194 / 0.301 & 0.178 / 0.270 & \underline{0.168} / \underline{0.259} & 0.171 / 0.270 & \textbf{0.165} / \textbf{0.254} \\
Traffic & 0.625 / 0.383 & 0.481 / 0.300 & 0.620 / 0.336 & 0.660 / 0.382 & \textbf{0.428} / \underline{0.282} & 0.472 / 0.301 & 0.466 / 0.287 & \underline{0.438} / \textbf{0.279} \\
Weather & 0.265 / 0.317 & 0.259 / 0.273 & 0.259 / 0.287 & 0.249 / 0.278 & 0.258 / 0.278 & 0.243 / \textbf{0.271} & \textbf{0.241} / \textbf{0.271} & \underline{0.242} / \underline{0.273} \\ \midrule
Count & 0 & 0 & 0 & 0 & 1 & \underline{2} & \underline{2} & \textbf{10} \\
\bottomrule
\end{tabular}%
}
\end{table*}

\textbf{Baselines}. To evaluate the forecasting performance of the proposed method, we compare it with a collection of representative and competitive models, including TimeXer \cite{ref16}, CycleNet \cite{ref17}, iTransformer \cite{ref9}, MSGNet \cite{ref18}, TimesNet \cite{ref19}, PatchTST \cite{ref8}, DLinear \cite{ref7}. These baselines cover a broad range of recent time-series forecasting architectures and provide a comprehensive comparison with the proposed approach. Following common experimental settings, the look-back length is fixed to 96 unless otherwise specified.

\textbf{Implementation}. We use AdamW \cite{ref20} with a learning rate of $10^{-3}$, a weight decay of $10^{-4}$, and a batch size of 32. Training runs for up to 100 epochs with an early-stopping patience of 10 epochs; validation MSE selects the checkpoint. We initialize U randomly and V to zero so that the fusion module initially implements an identity map. The router uses small random output weights and zero variable offsets. Seeds are 2024, 2025, and 2026. Baselines use official configurations with validation-only adjustments.

\subsection{Main Results}

Table II summarizes the multivariate forecasting performance of VarLagNet and the competing methods across seven real-world benchmarks. Overall, VarLagNet consistently outperforms the existing baselines, achieving the best results on 10 out of 14 MSE/MAE metrics, while ranking second on the remaining four metrics. When averaged over all datasets, VarLagNet achieves an MSE of 0.327 and an MAE of 0.334, corresponding to relative reductions of approximately 2.22\% and 1.89\%, respectively, compared with TimeXer, the strongest baseline in terms of overall average performance. These results demonstrate that the proposed method provides consistent improvements rather than gains limited to a particular dataset or evaluation metric.

More specifically, VarLagNet achieves the best performance in terms of both MSE and MAE on ETTh1, ETTh2, ETTm1, and Electricity, and further obtains the lowest MAE on ETTm2 and Traffic. Notably, on ETTh2, VarLagNet reduces the MSE from 0.368 to 0.361 and the MAE from 0.396 to 0.389 compared with TimeXer. Similar improvements can also be observed on Electricity, where VarLagNet achieves 0.165/0.254 in MSE/MAE, outperforming the second-best CycleNet with 0.168/0.259. Even in cases where VarLagNet does not achieve the best result, it remains highly competitive. For instance, its MSE on ETTm2 is only 0.002 higher than that of CycleNet, while on Weather it achieves an MSE of 0.242, only 0.001 behind the best-performing TimeXer. The consistently top-ranked performance across datasets with substantially different temporal characteristics validates the robustness and effectiveness of VarLagNet for multivariate time-series forecasting.

\subsection{Efficiency Analysis}

Table III reports the computational efficiency of different forecasting models on the Electricity dataset with an input length of 96 and a prediction length of 720. VarLagNet achieves the lowest MSE of 0.204 with 0.68M parameters and 176.74 MB of GPU memory. Among the compared methods, TimeXer obtains the second lowest MSE of 0.211 but requires 7.30M parameters and 950.26 MB of GPU memory. In comparison, VarLagNet reduces the forecasting error by 3.3\% while using 90.7\% fewer parameters and 81.4\% less GPU memory. VarLagNet is also considerably smaller than PatchTST, TimesNet, MSGNet, and iTransformer, whose parameter sizes range from 4.80M to 10.74M. DLinear and CycleNet require fewer parameters and less memory, but their MSE values increase to 0.245 and 0.212, respectively. Overall, VarLagNet maintains a relatively small model size while achieving the best forecasting performance among the compared methods.

\begin{table}[!t]
\centering
\caption{Efficiency on Electricity ($L=96$, $H=720$)}
\label{tab:efficiency}
\footnotesize
\setlength{\tabcolsep}{3.6pt}
\begin{tabular}{lccc}
\toprule
Model & Parameters (M) & MSE & Memory (MB) \\
\midrule
DLinear & \textbf{0.14} & 0.245 & \textbf{26.20} \\
PatchTST & 10.74 & 0.246 & 2201.42 \\
TimesNet & 5.60 & 0.220 & 2064.87 \\
MSGNet & 4.80 & 0.231 & 1698.54 \\
iTransformer & 6.72 & 0.225 & 203.01 \\
CycleNet & 0.42 & 0.212 & 70.67 \\
TimeXer & 7.30 & 0.211 & 950.26 \\
\textbf{VarLagNet} & 0.68 & \textbf{0.204} & 176.74 \\
\bottomrule
\end{tabular}
\end{table}

\subsection{Hyperparameter Sensitivity}

We further investigate the sensitivity of VarLagNet to two key hyperparameters, namely the fusion rank \emph{r} and the routing temperature $\tau$. The experiments are conducted on the Electricity dataset with L=96 and H=720, while all other settings are kept unchanged. As shown in Fig. 2, the forecasting performance remains relatively stable over a broad range of parameter values. For the fusion rank, increasing \emph{r} from 4 to 16 gradually reduces the MSE, suggesting that sufficient low-rank capacity is beneficial for modeling cross-variable dependencies. Further increasing \emph{r}, however, provides no additional improvement and slightly increases the prediction error. A similar trend is observed for the routing temperature. The best performance is obtained at $\tau=1$, whereas either a smaller or larger temperature results in moderate performance degradation. These results indicate that VarLagNet is not highly sensitive to the investigated hyperparameters and achieves stable forecasting performance around the default configuration of \emph{r} =16 and $\tau=1$.

\begin{figure}[!t]
\centering
\includegraphics[width=\columnwidth]{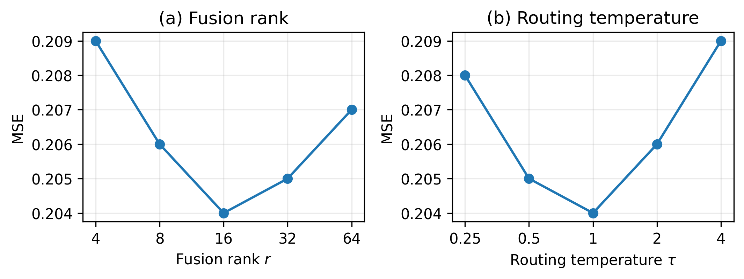}
\caption{Hyperparameter sensitivity of VarLagNet on Electricity ($L=96$, $H=720$). (a) Fusion rank $r$. (b) Routing temperature $\tau$.}
\label{fig:hyperparameters}
\end{figure}

\subsection{Ablation Study}

To evaluate the contribution of the main components in VarLagNet, we conduct ablation experiments on ETTh1, Electricity, and Traffic with L=96 and H=720. The three datasets contain substantially different numbers of variables, allowing us to examine the model under different multivariate settings. As reported in Table IV, replacing the input-dependent router with a static variable gate consistently degrades the forecasting performance. On Electricity, the MSE increases from 0.204 to 0.208. Sharing the routing weights across variables further increases the MSE to 0.211, while uniform branch averaging results in an MSE of 0.215. These results indicate that both window-dependent adaptation and variable-specific scale selection contribute to the forecasting accuracy.

Replacing the multi-scale filter bank with a single temporal scale also leads to consistent performance degradation. In particular, the \emph{d} = 1 variant obtains an MSE of 0.218 on Electricity, whereas using the larger \emph{d} = 32 branch improves the result to 0.213 but remains inferior to the full model. This suggests that the benefit of the proposed temporal module arises from combining multiple receptive fields rather than relying on a single large receptive field. Removing the factorized channel fusion also increases the prediction error across all three datasets, with a more pronounced degradation on Traffic. Overall, the results demonstrate the complementary contributions of adaptive lag routing, multi-scale temporal filtering, and cross-variable fusion.

\begin{table}[!t]
\centering
\caption{Ablation Study of VarLagNet ($L=96$, $H=720$)}
\label{tab:ablation}
\footnotesize
\setlength{\tabcolsep}{3.0pt}
\resizebox{\columnwidth}{!}{%
\begin{tabular}{lccc}
\toprule
Variant & ETTh1 & Electricity & Traffic \\
Metric & MSE/MAE & MSE/MAE & MSE/MAE \\
\midrule
\textbf{Full VarLagNet} & \textbf{0.462}/ \textbf{0.466} & \textbf{0.204}/ \textbf{0.292} & \textbf{0.472}/ \textbf{0.296} \\
Static variable gate & 0.468 / 0.470 & 0.208 / 0.296 & 0.480/ 0.301 \\
Shared-window gate & 0.471 / 0.472 & 0.211 / 0.299 & 0.485/ 0.304 \\
Uniform gate & 0.476 / 0.476 & 0.215 / 0.303 & 0.491/ 0.308 \\
Single scale \emph{d} = 1 & 0.481 / 0.479 & 0.218 / 0.306 & 0.497/ 0.312 \\
Single scale \emph{d} = 32 & 0.474 / 0.474 & 0.213 / 0.301 & 0.488/ 0.306 \\
w/o channel fusion & 0.466 / 0.469 & 0.210 / 0.298 & 0.486/ 0.305 \\
\bottomrule
\end{tabular}%
}
\end{table}

\section{Conclusion}

This paper presented VarLagNet, a compact forecasting architecture designed to capture heterogeneous temporal dependencies in multivariate time series. VarLagNet combines multi-scale depthwise temporal filtering with variable-specific lag routing, allowing each variable to adaptively select suitable temporal receptive fields according to the current input window. A factorized cross-variable mapping further enables efficient information exchange among variables with limited computational overhead. Experiments on seven real-world benchmarks demonstrate that VarLagNet achieves strong and consistent forecasting performance while maintaining a compact computational footprint. Ablation and sensitivity studies further verify the effectiveness and robustness of variable-specific routing, multi-scale temporal filtering, and factorized channel fusion. Future work will explore more flexible lag selection and input-adaptive cross-variable interaction mechanisms to further improve the model's ability to capture evolving temporal and inter-variable dependencies.

\IEEEtriggeratref{108}
\IEEEtriggercmd{\balance}
\bibliographystyle{IEEEtran}
\bibliography{VarLagNet_references}
\end{document}